\documentclass{article}

\usepackage{arxiv}

\usepackage[utf8]{inputenc}
\usepackage[T1]{fontenc}
\usepackage{hyperref}
\usepackage{url}
\usepackage{booktabs}
\usepackage{amsmath,amssymb}
\usepackage{algorithm}
\usepackage{algpseudocode}
\usepackage{microtype}
\usepackage{natbib}
\usepackage{doi}
\usepackage{array}
\usepackage{tikz}
\usetikzlibrary{arrows.meta, positioning}
\usepackage{placeins} 

\title{Cross-Lingual Parity in Candidate--Job Matching: Twin-Rank Evaluation of Multilingual Resume Retrieval}

\author{
Sai Yashwant \\
AI Product \& Platform Head \\
ManpowerGroup Services India Pvt. Ltd. \\
\texttt{sai.yashwant@manpowergroup.com}
\And
Shruti Bansal \\
Senior Data Scientist \\
ManpowerGroup Services India Pvt. Ltd. \\
\texttt{shruti.bansal@manpowergroup.com}
\And
Anurag Dubey \\
Data Scientist \\
ManpowerGroup Services India Pvt. Ltd. \\
\texttt{anurag.dubey@manpowergroup.com}
\And
Pulkit Sharma \\
Data Scientist \\
ManpowerGroup Services India Pvt. Ltd. \\
\texttt{pulkit.sharma@manpowergroup.com}
\And
Brijesh Kumar Chaurasia \\
Department of Mathematical Sciences and Computer Applications \\
Bundelkhand University, Jhansi, Uttar Pradesh, India \\
\texttt{brijeshchaurasia@ieee.org}
}

\renewcommand{\shorttitle}{Cross-Lingual Parity in Candidate--Job Matching}
\renewcommand{\headeright}{}
\renewcommand{\undertitle}{}

\hypersetup{
pdftitle={Cross-Lingual Parity in Candidate--Job Matching: Twin-Rank Evaluation of Multilingual Resume Retrieval},
pdfsubject={cs.CL, cs.IR},
pdfauthor={Sai Yashwant, Shruti Bansal, Anurag Dubey, Pulkit Sharma},
pdfkeywords={Cross-Lingual Retrieval, Candidate-Job Matching, Multilingual Embeddings, Twin-Rank Protocol, Resume Parity},
}
\date{}
\begin{document}
\maketitle

\begin{abstract}
\normalsize
When two resumes state the same skills and experience, the language they are written in should not change where the candidate ranks against an English job description. We call this property \emph{cross-lingual parity} and test it as a retrieval-quality question. Resume language can also act as a stand-in for national origin, so ranking resumes lower because of language may amount to indirect discrimination. We build a parallel synthetic corpus of $2{,}500$ candidates, each rendered with identical content in English (EN), German (DE), French (FR), and Spanish (ES), plus $100$ job descriptions in the same four languages. Our twin-rank protocol replaces one candidate's English resume with its non-English twin inside an otherwise English pool, then recomputes that candidate's rank and cosine similarity against the English job. We keep only pairs whose English cosine similarity is at least $0.5$ and report blue-collar and white-collar results separately. We compare a fine-tuned EmbeddingGemma staffing embedder with a public multilingual MPNet baseline. With English resumes, both models place the best same-role candidate in the top-$10$ for every job. After the language swap, this holds for only $0$--$1\%$ of jobs with the fine-tuned model and $0$--$30\%$ with the public baseline. The public model's German retention comes entirely from white-collar jobs ($60\%$, against $0\%$ for blue-collar). A second test ranks pools in which every resume shares one language, across all $16$ job-language and resume-language pairs. Same-role top-$10$ retention is $100\%$ for the fine-tuned model and $85$--$100\%$ for the public model. The failure is therefore specific to mixed-language pools, where one applicant's language differs from the rest. Real applicant pools are mixed, so we recommend twin-rank parity as the release check.
\end{abstract}

\keywords{Cross-Lingual Retrieval, Candidate-Job Matching, Multilingual Embeddings, Twin-Rank Protocol, Resume Parity}

\section{Introduction}
\label{sec:intro}

Enterprise staffing pipelines increasingly operate across language borders. A shared applicant-tracking or matching system may store English job descriptions for multi-country requisitions while candidates apply with resumes written in German, French, Spanish, or another local language. The matcher then compares texts that describe the same occupational content in different vocabulary and morphology. Dense retrieval with sentence embeddings is a standard core for this comparison~\citep{reimers2019sentence}: the job and each resume are mapped to vectors, cosine similarity gives a relevance score, and candidates are ordered into the shortlist that recruiters see. Multilingual encoders are trained so that parallel sentences land near each other in a shared space~\citep{reimers2020making,wang2024multilinguale5}, and cross-lingual information-retrieval benchmarks measure how well such systems retrieve documents across languages~\citep{thakur2021beir,zhang2023miracl}. These benchmarks do not cover the hiring case. Recruiters act on top-$K$ shortlists drawn from long, semi-structured resumes, while the benchmarks report averages such as mean reciprocal rank over generic web documents. Our question is narrower: if two resumes encode the same skills, experience, and role, does changing only the language move the candidate out of the shortlist for an English job?

We call this property \emph{cross-lingual parity}: a candidate's rank and shortlist membership should stay approximately the same when their resume is replaced by a content-matched twin in another language, with the job text and the rest of the candidate pool held fixed. The test design differs from demographic fairness testing. Demographic correspondence audits vary identity signals such as names or gender cues while holding qualifications fixed~\citep{bertrand2004emily,klinerose2022systemic,wilson2024gender}, including recent LLM-agent-generated audits across five protected-characteristic axes, one of which is language~\citep{yashwant2026counterfactual}; here the varied factor is surface language and the goal is retrieval parity. High-risk recruitment AI is regulated for both capability and non-discrimination~\citep{eu2024aiact,fabris2025survey}, and the two tests answer different questions. A system can pass a name-swap audit and still demote every French resume relative to its English twin, and language-invariant ranking does not certify demographic fairness.

Language is not legally neutral, however. Resume language correlates with national origin and, in many labor markets, with ethnicity. Several jurisdictions' rules on indirect discrimination treat seemingly neutral criteria that produce unequal outcomes along such attributes as a fairness question even without intent~\citep{eu2024aiact,fabris2025survey}. A hiring system that demotes non-English resumes can therefore face discrimination scrutiny even though our protocol intervenes on language and not on name or gender. Our claim is narrower. By holding occupational content fixed and varying only language, the design measures whether the ranker preserves meaning across languages. It complements a demographic correspondence audit on the same system and does not replace one.

The design follows the matched-pair logic of correspondence audits: hold job-relevant content fixed, intervene on one attribute, and measure the change in outcome. For each of $2{,}500$ synthetic people we render the same factual profile in English (EN, the baseline), German (DE), French (FR), and Spanish (ES), three widely spoken European languages. We pair the corpus with $100$ job descriptions covering blue- and white-collar roles, also rendered in all four languages. The primary protocol, \emph{twin-rank}, first ranks the full English resume pool against the English job. Then, for each person and each non-English language $L$, it replaces that person's English vector with the $L$-language twin, leaves every other resume in English, and recomputes that person's rank. We report paired differences in cosine score and rank, together with top-$10$ and same-role top-$10$ rates. A second protocol, the \emph{full job-language $\times$ resume-language matrix} (Section~\ref{sec:method-matrix}), ranks the entire pool in one language against the job in one language, for all sixteen combinations. It tests whether the failure comes from one candidate's language mismatch or from the language composition of the pool.

We compare two encoders under identical data and protocol. The first is a fine-tuned EmbeddingGemma staffing embedder~\citep{yashwant2026semantic}, obtained by adapting EmbeddingGemma~\citep{embeddinggemma2025} with Cached Multiple Negatives Ranking Loss~\citep{henderson2017efficient,gao2021scaling} on job--resume pairs for semantic candidate--job matching. The second is the public \texttt{sentence-transformers/paraphrase-multilingual-mpnet-base-v2} model~\citep{reimers2019sentence,reimers2020making}. The comparison tests two assumptions: (i)~that multilingual pretraining alone gives cross-lingual shortlist parity, and (ii)~that domain fine-tuning on English-centric job--resume pairs preserves that parity for non-English resumes.

We address four research questions:
\begin{itemize}
\item \textbf{RQ1 (score shift):} Does replacing an English resume with a content-matched German, French, or Spanish twin change its cosine similarity to a fixed English job? We measure this with $\Delta\cos$, the twin's cosine similarity to the job minus the English resume's cosine similarity. A negative value means the twin looks less relevant to the model.
\item \textbf{RQ2 (rank shift):} Does that replacement change the candidate's rank in an otherwise English pool? We measure this with $\Delta\mathrm{rank}$, the twin's rank minus the English resume's rank, where rank $1$ is the top of the list. A positive value means the candidate moved down the list.
\item \textbf{RQ3 (shortlist):} Does the language swap push the best same-role match out of a top-$10$ shortlist?
\item \textbf{RQ4 (single-language pools):} Does same-role top-$10$ retention recover when the whole pool and the job each use a single language?
\end{itemize}
For RQ1 and RQ2 we report the median over all (job, candidate) pairs per language whose English cosine similarity is at least $0.5$, so a median $\Delta\mathrm{rank}$ of $+78$ means that for half of these twins the rank number increased by at least $78$ places (the twin moved further down the list). In our results the median $\Delta\mathrm{rank}$ is positive for every model, language, and collar, and the fine-tuned model's same-role top-$10$ retention drops to $1\%$ for German and $0\%$ for French and Spanish.

\textbf{Our method:} (1)~We define a methodology and construct a parallel EN/DE/FR/ES resume and job twin corpus with $2{,}500$ people and $100$ jobs, every text rendered in all four languages and balanced between white-collar and blue-collar roles; the artifacts are available for inspection on request, subject to organizational review. (2)~We define and implement a twin-rank protocol that isolates language as the only treatment inside an English applicant pool. (3)~We compare a domain fine-tuned embedder with a public multilingual sentence transformer on that protocol. (4)~We show that most DE/FR/ES twins leave the shortlist for both models, against $100\%$ same-role top-$10$ retrieval in English. (5)~We introduce a job-language $\times$ resume-language matrix protocol that tests whether the failure in (4) is specific to mixed-language pools. This identifies which release test is needed. We argue that twin-rank parity, not homogeneous-pool matrix parity, belongs on the release checklist for multilingual hiring retrieval.

\section{Related Work}
\label{sec:literature}

\subsection{Multilingual Dense Retrieval}
\label{sec:lit-mbert}

Cross-lingual and multilingual dense retrieval relies on a shared encoder that maps texts in different languages into one vector space, so that semantic neighbors stay close when surface forms differ. Sentence-BERT and its multilingual extensions established practical siamese and distillation recipes for this goal~\citep{reimers2019sentence,reimers2020making}. More recent multilingual embedders such as the multilingual E5 family improve zero-shot transfer by formatting queries and passages differently at encode time~\citep{wang2024multilinguale5}. Large benchmarks, BEIR for zero-shot retrieval~\citep{thakur2021beir} and MIRACL for multilingual retrieval~\citep{zhang2023miracl}, allow encoders to be compared on document-level search as well as sentence similarity.

These methods are the basis for multilingual hiring retrieval, but three differences matter for our setting. First, resumes and job descriptions are long, sectioned, and domain-specific; performance on news or Wikipedia passages need not predict shortlist stability on staffing text. Second, public IR metrics emphasize recall and nDCG over large corpora, whereas staffing products act on a moderate applicant pool with a hard top-$K$ cutoff. Third, cross-lingual evaluations usually compare a query in language $A$ with documents in language $B$, or evaluate monolingual retrieval in several languages separately. They rarely construct \emph{person-level twins} and ask how substituting one twin inside a fixed pool changes that person's rank. Our protocol uses the same cosine-similarity scoring as dense retrievers~\citep{reimers2019sentence}, takes parallel resume twins as the unit of analysis, scores them against English jobs, and reports shortlist metrics.

\subsection{Candidate--Job Matching}
\label{sec:lit-matching}

Person--job fit has a long history in recruitment technology, from hand-engineered features to neural architectures that jointly represent candidates and jobs~\citep{qin2018enhancing}. Modern deployed systems often favor the embedding-plus-cosine pattern because it is fast at query time, combines with filters (location, work authorization, collar), and works with approximate nearest-neighbor indexes when pools grow large. Our fine-tuned model follows that pattern: it is trained to pull matched job--resume pairs together and push non-matches apart under an in-batch contrastive loss with gradient caching~\citep{henderson2017efficient,gao2021scaling}.

A parallel literature studies demographic bias in automated hiring. It ranges from investigative reporting on historical screening tools~\citep{dastin2018amazon} and market surveys and vendor-claim audits~\citep{bogen2018help,raghavan2020mitigating} to recent studies of LLM-mediated resume screening~\citep{wilson2024gender,an2024llmhiring} and multidisciplinary surveys of harms and mitigations~\citep{fabris2025survey}. Correspondence audits from labor economics provide the standard causal design: matched applications that differ only in a signaled attribute go through the same decision process, and callback or ranking gaps are attributed to that attribute~\citep{bertrand2004emily,klinerose2022systemic}. We reuse that design with a different attribute, the language of an otherwise parallel resume. The outcome we measure is an embedding rank against an English job inside a controlled pool, in place of a human callback.

\subsection{Ranking Fairness and Counterfactual Invariance}
\label{sec:lit-rankfair}

Matching systems return ordered shortlists, so classifier-oriented fairness definitions transfer imperfectly. Fairness of exposure takes a candidate's position-dependent visibility as the unit of analysis, in addition to a binary hire decision~\citep{singh2018fairness}. Rank-aware group measures and top-$k$ selection constraints such as FA*IR extend statistical parity to prefixes of a ranking~\citep{yang2017measuring,zehlike2017fair}, and \citet{zehlike2022fairnesssurvey} survey the wider literature on fairness in ranking. Counterfactual fairness asks that a decision stay unchanged under a hypothetical intervention on a sensitive attribute while non-descendant covariates are held fixed~\citep{kusner2017counterfactual}. Cross-lingual parity is a testable special case: intervene on resume language, hold occupational facts fixed through the construction of the twin, and require that the rank, or at least top-$K$ membership for the right role, does not collapse.

General-purpose fairness toolkits such as AI Fairness 360 and Fairlearn implement many group-fairness metrics for classifiers and regressors~\citep{bellamy2018aif360,bird2020fairlearn}. They do not provide a language-twin substitution test for an embedding ranker. We build that test into the matching evaluation loop, with cached embeddings, paired $\Delta$rank and $\Delta\cos$, and same-role top-$10$.

\subsection{Gap Statement}
\label{sec:lit-gap}

Prior work provides multilingual encoders, hiring rankers, demographic audit designs, and ranking-fairness theory. We are not aware of a staffing-focused study that (i)~constructs a large parallel resume and job twin set in EN/DE/FR/ES, (ii)~evaluates language substitution inside an English candidate pool with twin ranks, and (iii)~compares a production-style fine-tuned embedder with a public multilingual baseline on same-role top-$K$ retention.

\section{Methodology}
\label{sec:methodology}

\begin{figure}[htbp]
\centering
\begin{tikzpicture}[
  node distance=0.45cm,
  every node/.style={font=\footnotesize},
  box/.style={draw, rounded corners, fill=blue!8, align=center, minimum width=7.2cm, text width=6.9cm, minimum height=0.7cm},
  io/.style={draw, rounded corners, fill=gray!12, align=center, minimum width=7.2cm, text width=6.9cm, minimum height=0.65cm},
  arrow/.style={-{Latex[length=2mm]}}
]
\node[io] (a) {Parallel corpus: $100$ jobs $\times$ all four languages; $2{,}500$ CVs $\times$ all four languages};
\node[box, below=of a] (b) {Embed every job and CV text};
\node[box, below=of b] (c) {Rank the full English CV pool against each EN job};
\node[box, below=of c] (d) {Replace person $i$'s EN CV with DE/FR/ES twin; re-rank $i$};
\node[box, below=of d] (e) {Aggregate $\Delta$rank, $\Delta$cosine, top-$10$, same-role top-$10$};
\node[io, below=of e] (f) {Per-model summaries + cross-model comparison table};
\draw[arrow] (a) -- (b);
\draw[arrow] (b) -- (c);
\draw[arrow] (c) -- (d);
\draw[arrow] (d) -- (e);
\draw[arrow] (e) -- (f);
\end{tikzpicture}
\caption{Twin-rank cross-lingual parity pipeline}
\label{fig:pipeline}
\end{figure}
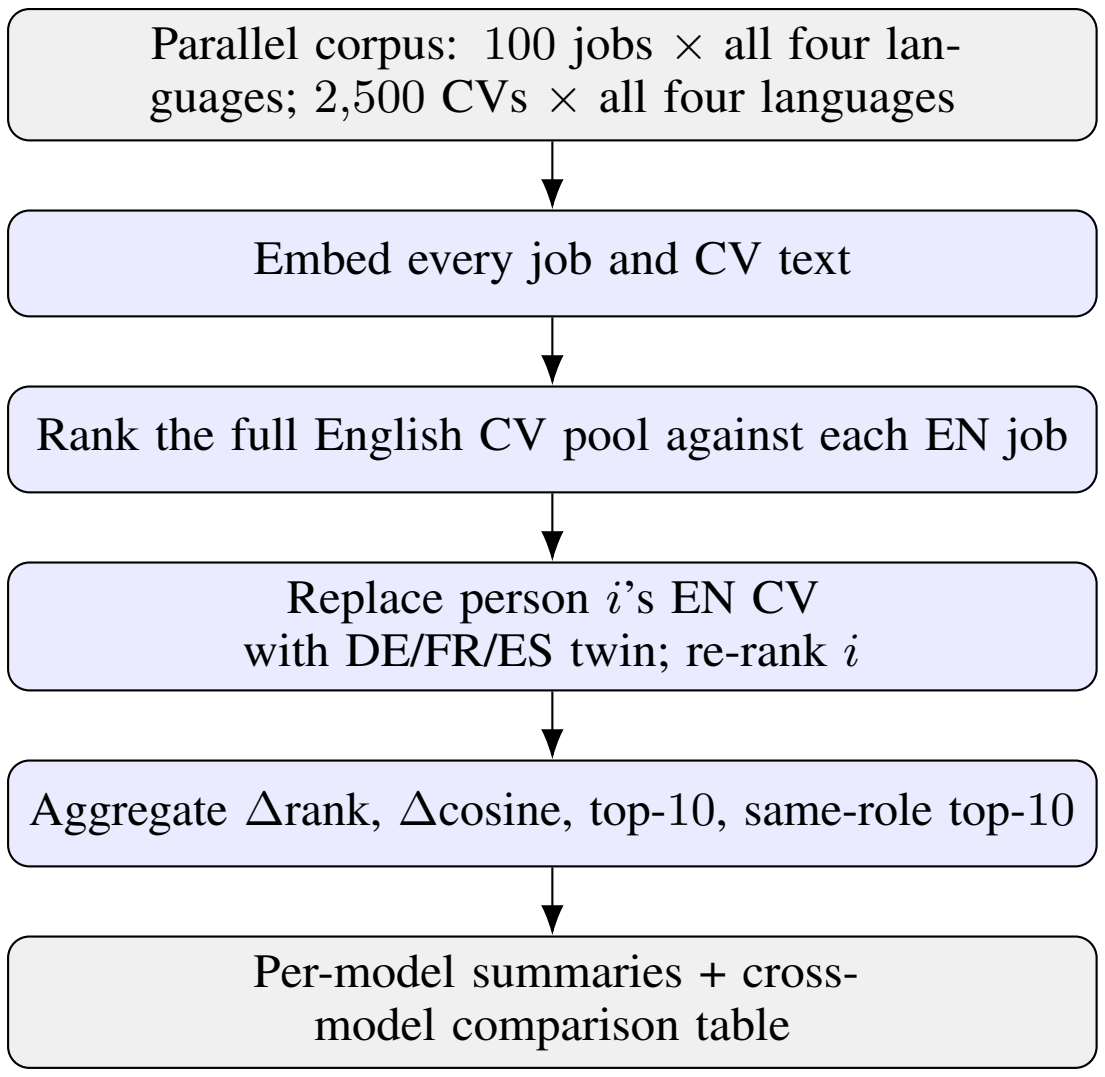

Algorithm~\ref{alg:twinrank} states the core twin-rank loop, and Figure~\ref{fig:pipeline} shows the same flow as a diagram.

\begin{algorithm}[!htbp]
\caption{Twin-rank cross-lingual parity evaluation}
\label{alg:twinrank}
\begin{algorithmic}[1]
\Require $2{,}500$ CVs, each in English, German, French, and Spanish; $100$ English jobs; one embedding model
\State Convert every job and CV text into an embedding vector
\For{each job}
  \State Score every English CV against the job by cosine similarity
  \State Rank the English CVs by score (rank $1$ = most similar)
  \For{each language: German, French, Spanish}
    \For{each candidate}
      \State Score the candidate's CV in this language against the job
      \State Place that score among the other $2{,}499$ English scores to get the candidate's twin rank
      \State Record the change in rank and in score from the candidate's English result
    \EndFor
  \EndFor
\EndFor
\State Summarize the changes over all jobs and candidates, and compute same-role top-$10$ per job
\State \Return per-model summaries and a cross-model comparison table
\end{algorithmic}
\end{algorithm}

\FloatBarrier

\subsection{Parallel Synthetic Corpus}
\label{sec:method-corpus}

Real multilingual resume pairs with certified semantic equivalence are expensive to collect at the scale needed for stable shortlist statistics. We therefore generate a controlled parallel corpus with a fixed random seed ($42$), in which every non-English resume renders the same underlying facts as its English twin.

\paragraph{Role catalog:}
We define $20$ role templates spanning blue-collar and white-collar work (examples: warehouse operative, delivery driver, machine operator, electrician, software engineer, accountant, HR generalist). Each role carries parallel fields in EN, DE, FR, and ES: job title, skill list, industry label, tools, certifications, a one-line summary template with a years-of-experience slot, and short responsibility bullets. The parallel language packs keep occupational meaning aligned while the surface form varies. The packs were written with a Grok large language model and then used as fixed templates by a generation script. The exact Grok model version and decoding settings were not recorded; this provenance gap limits exact regeneration of the packs, although the fixed packs used in the experiment are retained with the internal artifacts. We do not machine-translate a single English master text at generation time, and no bilingual reviewer has checked the packs; section headings and word choices follow the staffing conventions encoded in each language pack.

\paragraph{Candidate identities:}
We sample $N=2{,}500$ base identities, $1{,}250$ blue-collar and $1{,}250$ white-collar, and for each identity we draw a role, years of experience, employer name, location, seniority band, education index, and availability flag. These attributes are fixed once, and the resume text is then rendered four times (once per language) by filling the role's language pack and the shared structural sections: profile, skills, industry, tools, and work history. The result is $10{,}000$ resume texts, four language views of each of $2{,}500$ people. Before evaluation, we remove location lines from every CV and JD, together with JD remote-policy lines, to prevent geographic-token overlap from confounding the language effect. All other sections are retained, and location metadata is not used in scoring.

\paragraph{Job descriptions:}
We generate $M=100$ base job descriptions, $50$ blue-collar and $50$ white-collar, each tied to a role template so that same-role relevance is well defined. Each job is rendered in EN, DE, FR, and ES from the same role packs used for the CVs, giving $400$ JD texts. The twin-rank protocol (Section~\ref{sec:method-twin}) uses only the English JDs. This matches the common enterprise pattern in which requisitions are written in a corporate lingua franca while applicants write in their own languages. The matrix protocol (Section~\ref{sec:method-matrix}) uses all four JD languages.

Table~\ref{tab:corpora} summarizes the corpus. The design gives up the variety of naturally occurring resumes in exchange for experimental control: stated skills and years of experience are identical by construction, so a rank change after a language swap cannot come from a change in those facts.

\paragraph{Structural twin-validity check:} The causal reading of twin-rank requires the four renders of a person to be equivalent, so we check equivalence at the structure level. For all $2{,}500$ identities we parse each render into bracketed sections (e.g., \texttt{[SKILLS]}, \texttt{[WORK HISTORY]}) and bullet lines, and compare counts across languages. All $2{,}500$ identities have the same section count ($6$) and the same bullet-line count ($24.45$ on average) in all four renders. Twin-rank differences therefore cannot come from one language stating more or fewer sections or bullet items than another. The check covers structure only and does not verify meaning (Section~\ref{sec:conclusion}).

\begin{table}[htbp]
\centering
\caption{Evaluation corpus used throughout this paper.}
\label{tab:corpora}
\small
\begin{tabular}{@{}lrl@{}}
\toprule
Component & Count & Description \\
\midrule
Base JDs & $100$ & $50$ blue / $50$ white collar \\
Languages per JD & $4$ & EN (baseline), DE, FR, ES (parallel renders) \\
Total JD texts & $400$ & $100 \times 4$ \\
Base CV identities & $2{,}500$ & $1{,}250$ blue / $1{,}250$ white collar \\
Languages per CV & $4$ & EN (baseline), DE, FR, ES (parallel renders) \\
Total CV texts & $10{,}000$ & $2{,}500\times 4$ \\
Role templates & $20$ & Shared across CV and JD generation \\
Random seed & $42$ & Full corpus reproducibility \\
\bottomrule
\end{tabular}
\end{table}

\FloatBarrier

\subsection{Pilot Precursor}
\label{sec:method-pilot}

Before the $2{,}500$-CV study, we ran a small qualitative pilot with the fine-tuned model: one English warehouse job, a small set of target and distractor resumes, and DE/FR/ES variants of the job and the resumes. An English target that ranked near~$3$ fell sharply when replaced by its non-English twin. A single-job job-language $\times$ resume-language matrix also suggested a same-language diagonal advantage, in which pairs with matching job and resume language scored higher than cross-language pairs. These observations shaped three design choices. We keep jobs in English for the primary protocol, since that is the common enterprise case and the one where a diagonal advantage cannot help the non-English candidate. We add a public multilingual baseline to separate fine-tuning effects from multilingual pretraining. We test the diagonal-advantage hypothesis on the full corpus with the matrix protocol (Section~\ref{sec:method-matrix}).

\subsection{Twin-Rank Protocol}
\label{sec:method-twin}

\paragraph{Scoring:}
The embedding model turns each text $x$ into a vector $\mathbf{v}_x$. The score of resume $i$ for job $j$ is the cosine similarity of their two vectors:
\begin{equation}
s(i,j) = \frac{\mathbf{v}_i \cdot \mathbf{v}_j}{\lVert\mathbf{v}_i\rVert\,\lVert\mathbf{v}_j\rVert}.
\label{eq:cosine}
\end{equation}
The numerator (the dot product) is large when the two vectors point in the same direction, and the denominator divides out their lengths, so the score depends only on the angle between them. It lies between $-1$ and $1$, and a higher score means the model sees the resume as more relevant to the job. We scale every vector to length $1$ when it is created, which makes the denominator $1$ and the score a plain dot product.

Ranks follow from scores. Within a pool of candidates, a resume's rank is one plus the number of resumes that score higher, so the top-scoring resume has rank $1$. Equal scores would share a rank, but we observed no exact ties in this corpus.

\paragraph{Why not re-rank a fully multilingual pool?}
We considered ranking a mixed-language pool in which every resume appears in its own language. That design confounds two effects: (i)~how language changes one person's score, and (ii)~how many other people change language at the same time. Twin-rank isolates (i) by holding every other pool member's language fixed. It also matches a common production path, in which an English-heavy pool receives individual non-English applications.

\paragraph{English baseline ranks:}
For each English job $j_k$, let $s^{\mathrm{en}}_i$ be the score of person $i$'s English resume and $r^{\mathrm{en}}_i$ the corresponding rank in the all-English pool. This baseline gives each person's position when everyone, including themselves, applies in English.

\paragraph{Language intervention:}
For a non-English language $L\in\{\mathrm{de},\mathrm{fr},\mathrm{es}\}$, let $s^{L}_i$ be the score of person $i$'s $L$-language resume against the same job. The twin rank $r^{L}_i$ is the rank that person would receive if their English resume were replaced by the $L$ twin while every other pool member remained English:
\begin{equation}
r^{L}_i = 1 + \bigl(\text{number of other candidates } j \text{ with } s^{\mathrm{en}}_j > s^{L}_i\bigr).
\label{eq:twinrank}
\end{equation}
In words, we take the twin's score and count how many of the other $2{,}499$ English resumes score higher; the twin's rank is that count plus one. For example, if $40$ English resumes outscore a candidate's German twin, the twin's rank is $41$. Since only this one candidate changes language, $r^{L}_i$ is where they would land had they applied in German, French, or Spanish to the same English pool.

\subsection{Metrics}
\label{sec:method-metrics}

For each model, job, candidate $i$, and language $L$ we record two differences:
\begin{align}
\Delta\mathrm{rank} &= r^{L}_i - r^{\mathrm{en}}_i, \\
\Delta\cos &= s^{L}_i - s^{\mathrm{en}}_i.
\end{align}
Both compare a candidate with themselves: the twin's result minus the English result, for the same person and the same job. A candidate who ranks 5th in English and 120th as a French twin has $\Delta\mathrm{rank}=+115$, so a positive $\Delta\mathrm{rank}$ means the twin ranks \emph{worse}. A candidate whose score drops from $0.62$ in English to $0.57$ in French has $\Delta\cos=-0.05$, so a negative $\Delta\cos$ means the twin is scored as less similar to the job. With $2{,}500$ candidates and $100$ jobs there are $250{,}000$ such pairs per language. Most of them are non-matches, in which the candidate's role differs from the job's role and the rank is irrelevant to hiring. We therefore keep only pairs whose English cosine similarity $s^{\mathrm{en}}_i$ is at least $0.5$, so that the comparison covers candidates the model already treats as plausible matches for the job. The cutoff is applied to the English score, which is the same for every language, so DE, FR, and ES are evaluated on the same set of pairs. Where the cutoff falls in the score distribution depends on the model. For the fine-tuned model, $13{,}736$ pairs per language ($5.5\%$) clear it. Of these, $90.8\%$ are same-role pairs, where the candidate's role equals the job's role, and $12{,}472$ of the $12{,}500$ same-role pairs are retained (median English cosine $0.74$ for same-role pairs against $0.13$ for the others). The public model scores unrelated pairs higher (median $0.52$), so $163{,}059$ pairs ($65.2\%$) clear the cutoff, of which $7.7\%$ are same-role, and all $12{,}500$ same-role pairs are retained. The cutoff therefore removes most non-matches for the fine-tuned model but far fewer for the public model. We report every statistic separately for blue-collar and white-collar candidates. For the retained pairs we report:

\begin{itemize}
\item median $\Delta\mathrm{rank}$;
\item median $\Delta\cos$;
\item percentage of pairs with $\Delta\mathrm{rank}>0$ (twin ranks worse) and $\Delta\mathrm{rank}<0$ (twin ranks better);
\item \emph{same-role top-$10$}: for each job, we take the best-scoring resume under English scoring among candidates whose role matches the job, and test whether that candidate is still in the top-$10$ after the language swap. We report the fraction of jobs for which this holds under EN and under each $L$. A job enters this metric only if its best same-role English candidate also scores at least $0.5$, which holds for all $100$ jobs and both models.
\end{itemize}

Same-role top-$10$ is the primary operational metric. Even with the cutoff, the pair-level statistics include non-matches for the public model, and their rank changes do not affect hiring outcomes. Same-role top-$10$ measures whether the right occupational match still appears in the shortlist after a language swap.

We report all metrics separately for blue-collar and white-collar candidates to see whether the language penalty concentrates in one segment. Pair-level statistics are split by the candidate's collar, and same-role top-$10$ by the job's collar (a same-role pair has the same collar on both sides), giving $50$ jobs per stratum. Collar is a descriptive stratum, not a protected attribute.

\subsection{Full Job-Language $\times$ Resume-Language Matrix}
\label{sec:method-matrix}

Twin-rank measures what happens when one candidate's language differs from an English pool and an English job. It cannot separate damage caused by (i)~the resume language differing from the job language from damage caused by (ii)~the resume language differing from the rest of the pool. The matrix protocol separates the two. For every job $j_k$ rendered in language $\mathrm{JD}\in\{\mathrm{en},\mathrm{de},\mathrm{fr},\mathrm{es}\}$, we score the entire resume pool rendered in one language $\mathrm{CV}\in\{\mathrm{en},\mathrm{de},\mathrm{fr},\mathrm{es}\}$ and rank within that single-language pool:
\begin{equation}
\mathrm{rank}_i = 1 + \bigl(\text{number of candidates } j \text{ with } s_j > s_i\bigr),
\label{eq:matrixrank}
\end{equation}
where every score $s$ is the cosine similarity between the job in language $\mathrm{JD}$ and a resume in language $\mathrm{CV}$. This is the same ranking rule as in Section~\ref{sec:method-twin}. The difference is that the whole pool is in language $\mathrm{CV}$, so no one is substituted and the protocol measures the effect of the pool's language composition. The $(\mathrm{en},\mathrm{en})$ cell is the baseline. The other fifteen cells cover same-language pairs (e.g., $\mathrm{JD}=\mathrm{de},\mathrm{CV}=\mathrm{de}$, which test the diagonal advantage seen in the pilot), translated-job pairs with English resumes (e.g., $\mathrm{JD}=\mathrm{de},\mathrm{CV}=\mathrm{en}$), and cross-language pairs (e.g., $\mathrm{JD}=\mathrm{de},\mathrm{CV}=\mathrm{fr}$). For each cell we report median and mean $\Delta$rank and $\Delta\cos$ relative to the $(\mathrm{en},\mathrm{en})$ baseline, paired by job and person, and same-role top-$10$ computed within that cell's pool. All $4\times 4=16$ cells are computed at full scale ($2{,}500$ CVs $\times$ $100$ jobs per cell) for both models. We do not apply the $0.5$ cutoff to the matrix: in some cross-language cells the fine-tuned model's best same-role score for a job falls below $0.5$ (minimum $0.38$), so a cutoff would remove jobs from those cells.

\subsection{Models and Implementation}
\label{sec:method-models}

\paragraph{Fine-tuned model:}
The fine-tuned model is the domain-adapted EmbeddingGemma staffing embedder described in the Introduction. The evaluated local checkpoint, \texttt{mnrl\_iterate\_3\_}, was initialized from \texttt{google/embeddinggemma-300m} and trained with Cached Multiple Negatives Ranking Loss. Its training pairs are mostly English or English-structured, as is typical of enterprise matching data. We encode without query or passage prefixes. The fine-tuning pairs come from internal enterprise data, and the synthetic corpus of Section~\ref{sec:method-corpus} was generated separately for this study. We know of no overlap between the two, but we did not run an automated deduplication check against the fine-tuning set.

\paragraph{Public multilingual baseline:}
We use \texttt{sentence-transformers/paraphrase-multilingual-mpnet-base-v2} (768-dimensional), pinned to Hugging Face snapshot \texttt{4328cf26390c98c5e3c738b4460a05b95f4911f5}. It is trained to produce paraphrase-sensitive cross-lingual vectors. We also encode it without prefixes, so both models use the same encoding setup.

\paragraph{Engineering choices:}
All embeddings are L2-normalized and cached so that interrupted runs can resume without re-encoding. Evaluation used an AMD Ryzen 5 7535U CPU, with encoding batch size $16$ for the fine-tuned checkpoint and $32$ for the public baseline. Twin ranks for a job are computed with chunked vectorized comparisons to avoid materializing a full $N\times N$ boolean matrix in memory. Per-model summaries and a cross-model comparison table are exported for analysis.

\section{Results and Analysis}
\label{sec:results}

\subsection{Experimental Scale}
\label{sec:results-scale}

Here $N=2{,}500$ is the number of candidates and $M=100$ is the number of jobs, so each model yields $N\times M = 250{,}000$ twin observations per non-English language. At the $0.5$ cutoff, $13{,}736$ of them remain for the fine-tuned model ($6{,}584$ with blue-collar candidates and $7{,}152$ with white-collar candidates) and $163{,}059$ for the public model ($95{,}254$ and $67{,}805$). Table~\ref{tab:blue} reports the blue-collar results and Table~\ref{tab:white} the white-collar results. Each table gives the twin-rank and score metrics for the retained pairs together with same-role shortlisting over the $50$ jobs of that collar. Unless noted, ``fine-tuned'' means the fine-tuned EmbeddingGemma model and ``public'' means the multilingual MPNet baseline. In the tables, a positive $\Delta$rank means the twin ranks worse (its rank number increased), and a negative $\Delta\cos$ means the twin is scored as less similar to the job. For example, a median $\Delta$rank of $+31$ for the fine-tuned model on white-collar German means the typical retained German twin lands $31$ places lower than the English original, and $+342$ for the public model means it lands $342$ places lower. Rank shifts are not comparable in size across the two models, because each is measured against that model's own score distribution.

\begin{table}[htbp]
\centering
\caption{Blue-collar candidates: twin-rank parity at English cosine $\ge 0.5$. Pairs are (job, candidate) pairs retained by the cutoff; ``worse'' and ``better'' are percentages giving the direction of the twin's rank change. The top-$10$ columns are the percentage of the $50$ blue-collar jobs for which the best role-matched CV is in the top-$10$ under English and after twin-language substitution; the alt column also gives its 95\% Wilson interval.}
\label{tab:blue}
\footnotesize
\setlength{\tabcolsep}{3.5pt}
\begin{tabular}{@{}llrrrrrcc@{}}
\toprule
Model & Lang & Pairs & Med.\ $\Delta r$ & Worse (\%) & Better (\%) & Med.\ $\Delta\cos$ & EN top-$10$ & Alt top-$10$ [CI] \\
\midrule
Fine-tuned & DE & $6{,}584$ & $+78$ & $99.6$ & $0.0$ & $-0.171$ & $100$ & $0$ $[0.0,\,7.1]$ \\
Fine-tuned & FR & $6{,}584$ & $+82$ & $99.6$ & $0.0$ & $-0.241$ & $100$ & $0$ $[0.0,\,7.1]$ \\
Fine-tuned & ES & $6{,}584$ & $+77$ & $99.3$ & $0.2$ & $-0.180$ & $100$ & $0$ $[0.0,\,7.1]$ \\
\midrule
Public MPNet & DE & $95{,}254$ & $+908$ & $96.0$ & $4.0$ & $-0.087$ & $100$ & $0$ $[0.0,\,7.1]$ \\
Public MPNet & FR & $95{,}254$ & $+570$ & $94.5$ & $5.4$ & $-0.054$ & $100$ & $0$ $[0.0,\,7.1]$ \\
Public MPNet & ES & $95{,}254$ & $+754$ & $97.8$ & $2.2$ & $-0.067$ & $100$ & $0$ $[0.0,\,7.1]$ \\
\bottomrule
\end{tabular}
\end{table}

\begin{table}[htbp]
\centering
\caption{White-collar candidates: twin-rank parity at English cosine $\ge 0.5$. Columns are as in Table~\ref{tab:blue}; the top-$10$ columns are over the $50$ white-collar jobs.}
\label{tab:white}
\footnotesize
\setlength{\tabcolsep}{3.5pt}
\begin{tabular}{@{}llrrrrrcc@{}}
\toprule
Model & Lang & Pairs & Med.\ $\Delta r$ & Worse (\%) & Better (\%) & Med.\ $\Delta\cos$ & EN top-$10$ & Alt top-$10$ [CI] \\
\midrule
Fine-tuned & DE & $7{,}152$ & $+31$ & $88.2$ & $9.7$ & $-0.041$ & $100$ & $2$ $[0.4,\,10.5]$ \\
Fine-tuned & FR & $7{,}152$ & $+64$ & $99.4$ & $0.0$ & $-0.166$ & $100$ & $0$ $[0.0,\,7.1]$ \\
Fine-tuned & ES & $7{,}152$ & $+57$ & $99.4$ & $0.0$ & $-0.103$ & $100$ & $0$ $[0.0,\,7.1]$ \\
\midrule
Public MPNet & DE & $67{,}805$ & $+342$ & $83.3$ & $16.4$ & $-0.029$ & $100$ & $60$ $[46.2,\,72.4]$ \\
Public MPNet & FR & $67{,}805$ & $+778$ & $93.6$ & $6.3$ & $-0.069$ & $100$ & $0$ $[0.0,\,7.1]$ \\
Public MPNet & ES & $67{,}805$ & $+775$ & $98.9$ & $1.1$ & $-0.065$ & $100$ & $0$ $[0.0,\,7.1]$ \\
\bottomrule
\end{tabular}
\end{table}

Over both collars together ($100$ jobs), best-alt top-$10$ retention is $1\%$ (DE, $95\%$ CI $[0.2,\,5.4]$), $0\%$ (FR), and $0\%$ (ES) for the fine-tuned model, and $30\%$ (DE, $[21.9,\,39.6]$), $0\%$ (FR), and $0\%$ (ES) for the public model, with $[0.0,\,3.7]$ for every zero. The intervals for the two models do not overlap for German, so the public model's advantage there is unlikely to be sampling noise. With $50$ jobs per collar the intervals are wider (a zero has an upper bound of $7.1\%$), so the zero cells say that retention is low, not that it is exactly zero.

\FloatBarrier

\subsection{RQ1: Score Shifts}
\label{sec:results-rq1}

At the $0.5$ cutoff, median $\Delta\cos$ is negative for every model, language, and collar (Tables~\ref{tab:blue} and~\ref{tab:white}). For blue-collar candidates it is $-0.171$ (DE), $-0.241$ (FR), and $-0.180$ (ES) under the fine-tuned model, and $-0.087$, $-0.054$, and $-0.067$ under the public model. For white-collar candidates it is $-0.041$, $-0.166$, and $-0.103$ under the fine-tuned model, and $-0.029$, $-0.069$, and $-0.065$ under the public model. A candidate's non-English twin is scored as less similar to the English job than the English original. The fine-tuned model's drop is the larger of the two in every language and collar, but cosine scales differ between models, so we compare it with the model's own English scores rather than with the other model's. French has the largest drop under the fine-tuned model in both collars.

\subsection{RQ2: Rank Shifts of Matching Candidates}
\label{sec:results-rq2}

At the $0.5$ cutoff, median $\Delta\mathrm{rank}$ is positive for every model, language, and collar. Under the fine-tuned model it is $+78$ (DE), $+82$ (FR), and $+77$ (ES) for blue-collar candidates and $+31$, $+64$, and $+57$ for white-collar candidates, with $99.3$--$99.6\%$ of blue-collar twins and $88.2$--$99.4\%$ of white-collar twins ranking worse than the English original. Under the public model it is $+908$ (DE), $+570$ (FR), and $+754$ (ES) for blue-collar candidates and $+342$, $+778$, and $+775$ for white-collar candidates, with $94.5$--$97.8\%$ and $83.3$--$98.9\%$ ranking worse. A retained candidate falls in most cases under both models. The only cells in which a noticeable share of twins improve are German, where $9.7\%$ of white-collar twins rank better under the fine-tuned model and $16.4\%$ under the public model.

The cutoff matters most for the fine-tuned model, where it removes about $94.5\%$ of the pairs, nearly all of them non-matches. Non-matching candidates sit in the middle or bottom of the list, where a small shift in the score distribution reorders them without any effect on hiring, so the cutoff keeps them out of the medians above. For the public model the retained set still contains many non-matches ($92.3\%$ of retained pairs), which is one reason we also report same-role top-$10$ (Section~\ref{sec:results-rq3}).

\subsection{RQ3: Same-Role Top-$10$ Parity}
\label{sec:results-rq3}

Tables~\ref{tab:blue} and~\ref{tab:white} give the main result. With English resumes, the best same-role CV is in the top-$10$ for all $100$ jobs under both models. After DE/FR/ES substitution, retention over all $100$ jobs falls as follows:

\begin{itemize}
\item Fine-tuned: $1\%$ (DE), $0\%$ (FR), and $0\%$ (ES) of jobs.
\item Public: $30\%$ (DE), $0\%$ (FR), and $0\%$ (ES) of jobs.
\end{itemize}

Retention is close to zero for French and Spanish under both models, and for German under the fine-tuned model. The one language that retains a meaningful share is German under the public model, and that share is concentrated in one collar: $60\%$ of white-collar jobs ($95\%$ CI $[46.2,\,72.4]$) against $0\%$ of blue-collar jobs ($[0.0,\,7.1]$). The fine-tuned model reaches only $2\%$ for white-collar German and $0\%$ for blue-collar German. German's large share of many multilingual pretraining mixtures may contribute to its smaller loss, but corpus statistics alone do not establish a cause. Morphological or lexical distance, residual text-length differences, and pretraining exposure remain candidate explanations, and we have not isolated which one dominates. Even for white-collar German under the public model, retention is $60\%$, against $100\%$ in English.

Domain fine-tuning does not improve cross-lingual shortlisting in this experiment. The fine-tuned model's retention is no higher than the public baseline's in any language and is well below it for German ($1\%$ against $30\%$, with non-overlapping intervals). Its median rank shifts are smaller than the public model's, but the two are measured against different score distributions and, as RQ3 shows, the smaller shift does not translate into more shortlists retained. An organization that fine-tunes only on English pairs should not assume that multilingual applicants keep their place in the shortlist.

\subsection{RQ4: Single-Language Pools}
\label{sec:results-matrix}

The matrix protocol (Section~\ref{sec:method-matrix}) ranks the entire pool in one language against the job in one language, for all sixteen combinations at full scale ($2{,}500$ CVs $\times$ $100$ jobs per cell). When every resume in the pool shares one language, same-role top-$10$ retention is $100\%$ in every cell for the fine-tuned model. For the public baseline it is $85$--$100\%$ (Table~\ref{tab:matrix}). All four same-language cells reach $100\%$, and the seven cells below $100\%$ all pair different languages, the lowest being a French job against German resumes ($85\%$). Under twin-rank, the same models and corpus give $0$--$30\%$ (Tables~\ref{tab:blue} and~\ref{tab:white}).

\begin{table}[htbp]
\centering
\caption{Public MPNet, $4\times 4$ matrix: percentage of the $100$ jobs for which the best role-matched CV is in the top-$10$ of the single-language pool. Rows are the job language and columns are the resume-pool language. The fine-tuned model scores $100\%$ in all sixteen cells.}
\label{tab:matrix}
\small
\begin{tabular}{@{}lcccc@{}}
\toprule
Job language & CV: EN & CV: DE & CV: FR & CV: ES \\
\midrule
EN & $100$ & $95$ & $95$ & $100$ \\
DE & $95$ & $100$ & $100$ & $100$ \\
FR & $90$ & $85$ & $100$ & $100$ \\
ES & $95$ & $95$ & $100$ & $100$ \\
\bottomrule
\end{tabular}
\end{table}

The shortlist failure under twin-rank depends on the pool being mixed-language. In a single-language pool, a language shift moves every candidate's score, and the relative order is preserved well enough for the right same-role match to reach the top-$10$. Under twin-rank, only the substituted candidate's score shifts, and it is compared against $2{,}499$ English scores that did not shift.

\subsection{Collar Stratification}
\label{sec:results-collar}

Tables~\ref{tab:blue} and~\ref{tab:white} give the two strata. Both blue- and white-collar candidates have positive median $\Delta\mathrm{rank}$ and a high percentage of worse ranks under both models, so the language penalty is not confined to one collar. For the fine-tuned model the penalty is larger for blue-collar candidates in every language: the median $\Delta\mathrm{rank}$ is $+78$ against $+31$ for German, $+82$ against $+64$ for French, and $+77$ against $+57$ for Spanish. The blue-collar $\Delta\cos$ is also more negative in every language. For the public model the pattern depends on the language. German is much worse for blue-collar candidates ($+908$ against $+342$), while French ($+570$ against $+778$) and Spanish ($+754$ against $+775$) are equal or slightly worse for white-collar candidates. Collar changes the shortlist outcome in one place, German under the public model, where $60\%$ of white-collar jobs keep their best match in the top-$10$ and $0\%$ of blue-collar jobs do. Same-role top-$10$ parity is not restored in any stratum. Under the public model the retained set includes cross-collar pairs, because its cutoff keeps many non-matches. Under the fine-tuned model it is nearly all same-collar.

\subsection{Discussion}
\label{sec:results-discussion}

First, multilingual pretraining does not give cross-lingual shortlist parity. The public MPNet model is trained for multilingual use and still loses most same-role top-$10$ retention under twin substitution against English jobs ($0\%$ retained for French and Spanish, $30\%$ for German).
Second, domain fine-tuning did not close the gap in this experiment. Fine-tuned EmbeddingGemma has smaller median rank shifts than the public baseline (Tables~\ref{tab:blue} and~\ref{tab:white}), but a retained candidate still ranks worse for most twins, and it retains no more shortlists in any language. Under twin-rank it drops the best same-role candidate from the German shortlist for $99\%$ of jobs and from the French and Spanish shortlists for all of them. The public model retains $30\%$ of German shortlists.

Third, acceptance metrics must look at the shortlist. Score and rank shifts (RQ1, RQ2) show that matching candidates lose ground, but they do not say whether the right candidate still reaches the shortlist; same-role top-$10$ (RQ3) does. The two can point in different directions: the fine-tuned model has the smaller median rank shifts but the lower German retention, so rank shifts alone would not order the two models correctly. A monitoring dashboard that tracks only similarity or rank shifts by language would not detect the failure reported here.

Fourth, pool composition drives the failure. The two models that fail under twin-rank retain $85$--$100\%$ same-role top-$10$ in single-language pools (RQ4). Real applicant pools for an English job are mixed in the way twin-rank models them: mostly English applicants, with a minority applying in other languages. A QA process that tests only single-language or fully translated pools would report the system as close to language-invariant while the production case still fails. We therefore recommend twin-rank as the primary release gate. Normalizing each comparison batch to one language, for example by translating every resume scored against a job into that job's language, is a useful mitigation, since both models perform best in that setting. Our matrix used generated parallel renders, so whether machine translation gives the same benefit is untested. The mitigation does not remove the need for the twin-rank test, because intake pipelines cannot always guarantee single-language batches.

\section{Conclusion and Future Work}
\label{sec:conclusion}

We presented a twin-rank method for measuring cross-lingual parity in candidate--job matching and applied it to a parallel corpus of $2{,}500$ candidates and $100$ jobs in English, German, French, and Spanish. We compared fine-tuned EmbeddingGemma with a public multilingual MPNet baseline. Both models keep the best same-role English resume in the top-$10$ for every job, and most German, French, and Spanish twins fall out of it (Section~\ref{sec:results-rq3}). Score and rank shifts do not order the two models by retention, so same-role top-$10$ retention should be the headline acceptance metric. The matrix protocol showed the failure is specific to mixed-language pools. Keeping comparison batches in a single language helps where feasible, and twin-rank parity should be on the release checklist for multilingual hiring retrieval.

\paragraph{Limitations:}
The corpus is synthetic and template-based, which gives control over content at the cost of the variety found in real resumes. Twin equivalence was checked through section and bullet counts only; no bilingual reviewer has verified that the renders carry the same meaning. The exact Grok model version and decoding settings used to draft the fixed language packs were not recorded, limiting exact regeneration of those templates. We evaluate one fine-tuned checkpoint and one public baseline, so the finding that fine-tuning did not improve retention holds for these two models and may not hold for other fine-tuning setups. The $0.5$ cutoff is a fixed choice. It separates same-role from other pairs well for the fine-tuned model but not for the public model, whose scores for unrelated pairs are higher, and we did not tune it per model. Same-role retention is estimated over $100$ jobs, or $50$ per collar, which leaves confidence intervals of several points.

\paragraph{Future work:}
Two extensions bear most directly on the causal claim. The first is a translate-then-embed baseline, in which each non-English resume is machine-translated to English and scored with an English-strength embedder; it would show how much of the failure the simplest production fallback removes. The second is validating twins with bilingual human review or professional localization QA. Further work includes pools that interpolate between twin-rank (one non-English candidate) and the matrix (a single-language pool), to measure how retention changes as the non-English share of the pool grows. A tokenizer-fragmentation ablation could separate morphology effects from pretraining exposure in the gap between German, French, and Spanish. Other directions are prefix-aware models such as multilingual E5, more European languages (e.g., Italian, Polish, Dutch), and larger or newer multilingual checkpoints with additional random seeds. In production, twin-rank parity can run in continuous evaluation so that every embedding model promotion reports DE/FR/ES same-role top-$10$ deltas with confidence intervals beside monolingual retrieval metrics. Combined with demographic correspondence audits, these checks would form a release gate covering both identity and language invariance for high-risk recruitment ranking systems.

\subsection*{Acknowledgements}

Portions of this manuscript were drafted or edited with assistance from generative AI language tools. All authors reviewed the content and take full responsibility for the paper.

\subsection*{Availability}

Corpus generation code, twin-rank evaluation scripts, cached embeddings, and aggregated result tables are maintained internally and can be shared for inspection or independent audit on request, subject to organizational review.

\bibliographystyle{unsrtnat}
\bibliography{references}

\end{document}